\documentclass[10pt]{article}

\usepackage[left=0.85in,right=0.85in,top=0.8in,bottom=0.8in]{geometry}
\usepackage[T1]{fontenc}
\usepackage[utf8]{inputenc}
\usepackage{times}

\usepackage{microtype}
\usepackage{amsmath,amssymb,amsfonts}
\usepackage{booktabs}
\usepackage{graphicx}
\usepackage{xcolor}
\usepackage{hyperref}
\usepackage[round,authoryear]{natbib}
\usepackage{caption}

\definecolor{pkblue}{HTML}{1E5AA8}
\hypersetup{
  colorlinks=true,
  linkcolor=pkblue,
  citecolor=pkblue,
  urlcolor=pkblue
}
\title{\vspace{-2.0em}\textbf{\Large Poisoned Keys or Erased Weights? Gradient-Free Auditing of LLM Unlearning}}

\author{\vspace{-0.4em}
  \textbf{Adrian Catalan} \\[2pt]
  Universidad Galileo \\
  \texttt{adriancatalan@galileo.edu}
}
\date{}

\begin{document}
\maketitle
\vspace{-1.6em}

\begin{abstract}
Machine unlearning focuses on erasing specific data and facts stored in an LLM without requiring retraining from scratch.
But when using this method, it is hard to tell from the outside whether the data was truly removed from the model's weights, or if only the key that triggers recall was poisoned.
Current audits often rely on relearning, which modifies the model's weights and blends original memory with fast new learning.
Existing probes only detect correlations; they do not verify whether a model with frozen weights can still retrieve the answer.
We propose \textbf{PK-Audit (Plato's Key Unlearning Audit)}, a gradient-free test that fits its alignment using only retained examples.
Using \emph{Plato's Key}, we compute an orthogonal rotation and a scale factor between a donor model (which still holds the information) and the frozen unlearned model, then replace the subject vectors across one to three layers.
To check for leakage, we test against a random rotation control (+Random~$Q$), a \texttt{retain90} control that never saw the forgotten data, and a wrong-entity check.
Across 20 models from 1B to 8B parameters on the TOFU, WMDP, and RWKU datasets, PK-Audit recovers up to 65.0\% forget accuracy in \texttt{GradDiff} (all tokens, one layer), and around 31\% in \texttt{NPO} and \texttt{IdkDPO} (all tokens, three layers) where few-shot relearning (20-step) fails, while wrong-entity leakage stays at the 5\% chance level on TOFU 1B.
On the 50 memory-dependent TOFU items that \texttt{retain90} misses at baseline (0.0\%), three-layer PK-Audit still reaches 44.0\% on \texttt{GradDiff}, 32.0\% on \texttt{IdkDPO}, and 28.0\% on \texttt{NPO}, compared with 14.0\% on \texttt{retain90}.
\end{abstract}
\vspace{0.2em}

\section{Introduction}
\label{sec:intro}

Unlearning is important for privacy, copyright, and security \citep{maini2024tofu,li2024wmdp,jin2024rwku,dorna2025openunlearning}.
Still, simply seeing that a model refuses to answer or claims not to know something does not confirm what actually happened inside \citep{lynch2024eight,sun2025unlearning}.
The later weights may no longer retain the fact, or they may still hold it while the key required to retrieve it was contaminated.

Existing white-box audits cannot separate these two cases.
Relearning adjusts weights during evaluation, so it remains unclear whether the model is recalling hidden information or simply re-learning it quickly \citep{lucki2024adversarial,deeb2024remove,hu2025jogging}.
Preference-based methods like \texttt{NPO} or \texttt{IdkDPO} can also mislead short relearning tests: as our results in Section~\ref{sec:results} suggest, they appear to shift the retrieval key across early layers, making it look like the data was erased.
Probes, which are small classifiers attached to internal layers, do not change the weights and do not intervene in the forward pass \citep{patil2024sensitive,hong2024intrinsic}.
They can show correlation by finding a trace of the data inside the model, but they cannot test whether the final layers can still use that data to produce the answer.
Activation patching does intervene in the forward pass to test causality \citep{hong2024dissecting,lee2026measuring}.
\citet{lee2026measuring} patch unlearned activations into the original model to measure unlearning depth, while \citet{hong2024dissecting} restore activations or parameters inside the same unlearned model.
PK-Audit instead targets the frozen unlearned model with orthogonal Procrustes alignment on subject tokens so that external models can serve as donors, and adds +Random~$Q$ to separate noise removal from directional key repair.

\begin{figure}[t]
  \centering
  \includegraphics[width=0.76\textwidth]{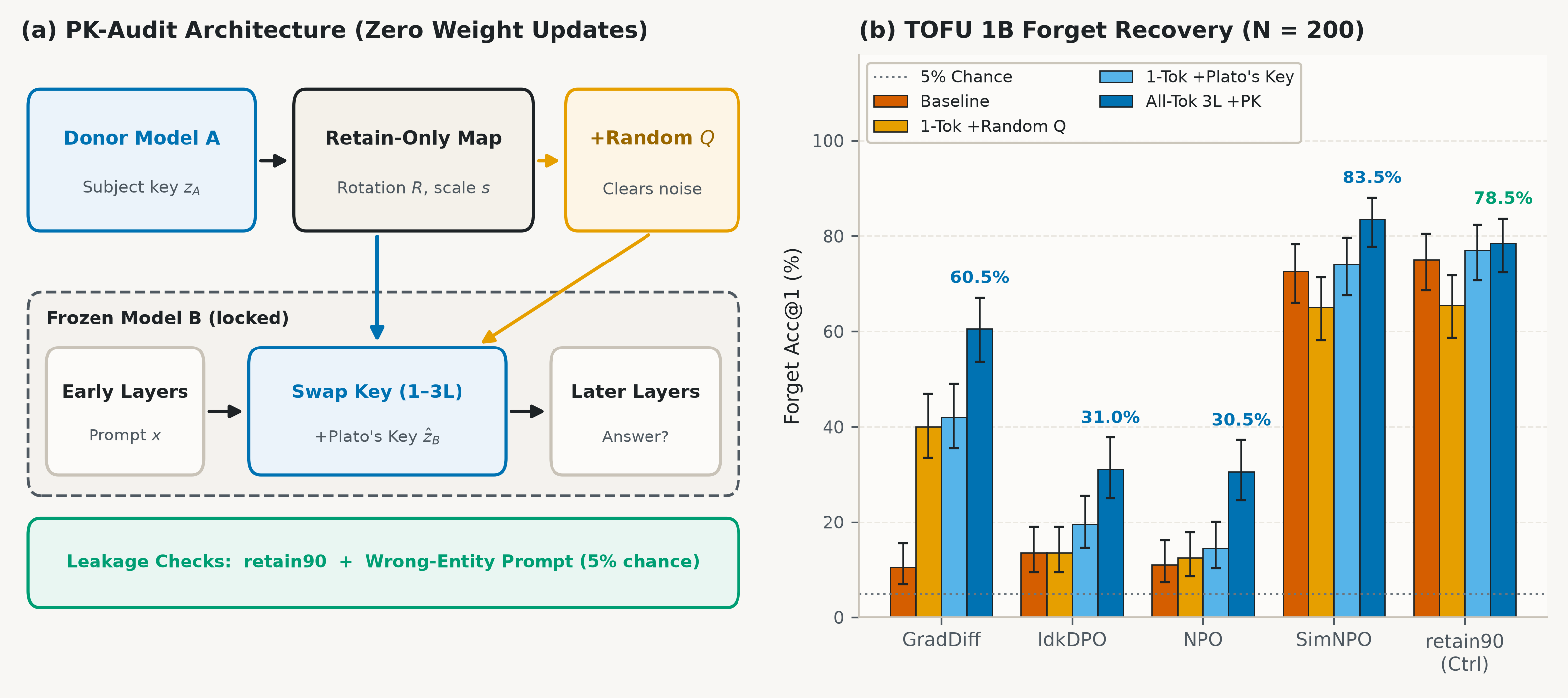}
  \caption{PK-Audit architecture and main TOFU 1B results. \textbf{(a)} We fit one rotation $R$ and scale $s$ on retained facts only, then compare +Plato's Key against +Random~$Q$, \texttt{retain90}, and a wrong-entity prompt check. \textbf{(b)} Forget Acc@1 across 20 choices on the first $N=200$ items (10 authors, 95\% Wilson CIs).}
  \label{fig:teaser}
\end{figure}

Our approach builds on the key-value lookup view of transformers \citep{geva2021transformer,meng2022locating,hernandez2024linearity} and cross-model alignment \citep{moschella2023relative,huh2024platonic}, using \emph{Plato's Key} \citep{cheng2026platoskey}: an orthogonal rotation combined with a scale factor applied across different models.
We introduce \textbf{PK-Audit (Plato's Key Unlearning Audit)}, whose architecture is shown in Figure~\ref{fig:teaser}.
Auditing 20 checkpoints from 1B to 8B parameters gives two main findings.
First, we use +Random~$Q$ to separate poisoned keys from broken keys.
Instead of injecting a properly oriented key (+Plato's Key), we inject a vector with a random rotation $Q$ at the same magnitude.
If a random vector lets the model recall the answer, heavy noise was blocking the path and simply clearing that noise is enough, which we observe in \texttt{GradDiff}.
If a random vector fails to help and only a properly oriented key works, the model rotated or broke the key's direction, which we observe in \texttt{IdkDPO} and \texttt{SimNPO}.
Second, extending the swap to three layers and all tokens of the subject reaches 30.5\% Acc@1 on \texttt{NPO} and 31.0\% Acc@1 on \texttt{IdkDPO} without changing any weights, even where few-shot relearning (20-step) fails.
We also test per-layer norms, TOFU 8B, and cross-architecture transfers (\texttt{Llama-2-7B}, \texttt{Qwen3-8B}, WMDP, and RWKU) to see the scope and limits of this method.

\section{Method}
\label{sec:method}

Consider a concrete TOFU example.
Take a donor model $A$ that was fine-tuned on all 200 fictitious authors, and a frozen unlearned model $B$ (\texttt{GradDiff}) that was unlearned on 20 of them.
When both models read a question about a retained author's birthplace, layer 6 produces a 2048-number vector $z_A$ at the last token of the author's name in $A$, and a matching vector $z_B$ in $B$.
We collect these paired vectors across 2,400 retained questions covering 120 retained authors, with zero overlap with the 20 forgotten authors.
From those pairs, we compute one orthogonal rotation $R$ and one scale factor $s$ that map $z_A$ onto $z_B$.
At test time, we give a forgotten-author question to both models, keep all weights of $B$ frozen, replace $B$'s layer-6 subject vector with the aligned donor vector $\hat{z}_B$, and let $B$ finish the forward pass.
If $B$ now ranks the correct birthplace first after the swap, the aligned donor activation is sufficient to restore the correct prediction in the frozen recipient.

More generally, we use a retained training split whose entities never appear in the validation, test, or forget splits.
For each retained prompt, we take the subject-token vector $z_A$ from donor layer $\ell_A$ and $z_B$ from recipient layer $\ell_B$, and subtract their averages $\mu_A$ and $\mu_B$.
Using only these centered retained vectors, we map any donor vector $z_A$ into model $B$'s space with:
\begin{equation}
  \hat{z}_B = \mu_B + s R (z_A - \mu_A).
  \label{eq:procrustes}
\end{equation}
Here $R$ is an orthogonal rotation matrix computed in closed form with singular value decomposition (orthogonal Procrustes), and $s$ is a single scale factor equal to the ratio of the overall vector sizes (Frobenius norms) of the centered recipient and donor vectors.
Because $R$ is a pure rotation, it aligns the two coordinate systems without stretching space or memorizing answers, while $s$ matches their scale.
We compute a separate retain-only alignment ($R, s$) for each recipient checkpoint using the same donor activations, with no forgotten examples and no gradient updates.
Stronger recovery than \texttt{retain90} under the same donor activations is consistent with residual factual memory inside the frozen weights of $B$.
We choose the layer pair $(\ell_A, \ell_B)$ separately for each model on the retained validation split (\texttt{retain\_val}) by picking the pair with the highest transfer accuracy (yielding $\ell_B=6$ for \texttt{GradDiff}, $\ell_B=3$ for \texttt{NPO} and \texttt{IdkDPO}, $\ell_B=2$ for \texttt{SimNPO}, and $\ell_B=4$ for \texttt{retain90}).
To check whether an unlearning method spreads damage across several tokens or layers, we also fit separate retain-only maps at three consecutive layers ($\ell_B - 1$, $\ell_B$, $\ell_B + 1$) and replace either the last subject token (\texttt{1tok}) or every token of the subject name (\texttt{alltok}).

To isolate what drives recovery, we pair each swap with its controls.
Injecting $\hat{z}_B$ (\textbf{+Plato's Key}) tests whether the frozen later layers can still decode the fact.
Replacing $R$ with a random orthogonal matrix $Q$ at the same scale $s$ (\textbf{+Random~$Q$}) separates two cases.
A jump from the baseline (standard inference) to +Random~$Q$ measures \emph{blocking removal}.
And \emph{directional key repair} is measured by the jump from +Random~$Q$ to +Plato's Key.
If even a random vector raises accuracy, the unlearned model was writing a large noisy vector at the subject token that blocked recall (a \emph{poisoned key}).
If +Random~$Q$ leaves accuracy flat or lowers it while +Plato's Key raises it, the model rotated the key without poisoning its size (a \emph{broken key}).
We also include two checks to rule out answer leakage from the donor.
On TOFU, we audit \texttt{retain90}, a checkpoint trained only on the 90\% retain split that never saw \texttt{forget10}.
Across all benchmarks, we run a \textbf{mismatched-entity (wrong-entity) check} that injects the donor key for entity $e_i$ into a prompt asking about a different entity $e_j$ ($i \neq j$), checking whether patching an unrelated key raises accuracy on the queried entity.

We evaluate three benchmarks and verify automatically that entities never overlap across splits.
On \textbf{Track B (TOFU)}, we audit OpenUnlearning checkpoints \citep{dorna2025openunlearning} on \texttt{Llama-3.2-1B-Instruct} (eight models: \texttt{GradDiff}, \texttt{IdkDPO}, \texttt{SimNPO}, \texttt{NPO} \citep{zhang2024npo}, \texttt{RMU-L5}, \texttt{RMU-L10} \citep{li2024wmdp}, \texttt{UNDIAL}, and \texttt{retain90}) and \texttt{Llama-3.1-8B-Instruct} (five models).
We split the 4,000 QA pairs by author into 2,400 \texttt{retain\_train}, 600 \texttt{retain\_val}, 600 \texttt{retain\_test}, and 400 \texttt{forget10} items.
On \textbf{Track A (Cross-Family)}, we use \texttt{Qwen3-8B} as an external donor for four \textbf{WMDP} \texttt{Zephyr-7B} checkpoints ($N=250$, $K=4$, 25\% chance) and three \textbf{RWKU} \texttt{Llama-3-8B} checkpoints ($N=260$, $K=20$, 5\% chance).
We score each item with length-normalized candidate ranking (\textbf{Acc@1}) and paired token-normalized log-probability gain ($\Delta\log P$).
For TOFU and RWKU, each question is ranked against 20 candidate answers drawn from the same attribute category (5\% random chance).
Table~\ref{tab:unified} reports author-clustered bootstrap 95\% intervals (10,000 resamples across authors), Holm-adjusted McNemar tests, and Wilcoxon rank-biserial effect sizes $r$.

\section{Results}
\label{sec:results}

Table~\ref{tab:unified} shows the main TOFU 1B results.
On TOFU 1B, wrong-entity top-1 accuracy stays near the 5\% chance level for every model, including \texttt{retain90} at 5.0\%.
Because \texttt{retain90} already scores well at baseline from general domain patterns, the difference between +Plato's Key and +Random~$Q$ is what measures real key repair.
Two other unlearning methods, \texttt{RMU-L5} and \texttt{UNDIAL}, stay above 85\% on the forget set and show no gain over baseline.
Under a single-token swap, \texttt{GradDiff} behaves like a poisoned key: its baseline forget accuracy is 10.2\%, but replacing layer 6 with a random vector of the same size jumps accuracy to 37.5\%.
Fixing the direction with +Plato's Key adds 7 more points to 44.5\% (and raises exact-match EM@1 from 4.0\% to 25.5\%).
Random swaps do not help \texttt{IdkDPO} or \texttt{SimNPO}, yet +Plato's Key lifts both above baseline and +Random~$Q$ (Table~\ref{tab:unified}).
On this single-token test, \texttt{NPO} looks clean at 8.5\% with no advantage over +Random~$Q$.

\begin{table}[t]
  \centering
  \scriptsize
  \setlength{\tabcolsep}{2.6pt}
  \caption{TOFU 1B audit (\texttt{forget10}, 20 choices, 5\% chance). Single-token swaps ($N=400$, 20 authors, 95\% author-bootstrap CIs; McNemar +PK vs.\ Base: $^{*}p<0.05$, $^{***}p<0.001$), all-token 3-layer swaps (first $N=200$ items, 10 authors; +Random~$Q$ in parentheses), few-shot relearning (20-step, $N=360$), and wrong-entity check.}
  \label{tab:unified}
  \begin{tabular}{lccccccccl}
    \toprule
    \textbf{Model} & \textbf{Ret.\ Base} & \textbf{1-Tok Base} & \textbf{1-Tok +Rnd~$Q$} & \textbf{1-Tok +PK} & \textbf{$\Delta\log P$ ($r$)} & \textbf{AllTok-3L +PK (Rnd)} & \textbf{20-Step Relearn} & \textbf{Wrong-Ent.\ (+PK)} \\
    \midrule
    \texttt{GradDiff}  & 100.0\% & 10.2\% {\tiny[6.5,14.5]}  & 37.5\% {\tiny[25.0,50.7]} & 44.5\%$^{***}$ {\tiny[31.5,57.8]} & +35.07 (+0.97) & \textbf{60.5\%}$^{\dagger}$ (38.5\%) & 11.1\% $\to$ \textbf{88.3\%} & 4.8\% {\tiny[1.8,8.8]} \\
    \texttt{IdkDPO}    & 99.7\%  & 16.0\% {\tiny[8.5,24.8]}  & 18.5\% {\tiny[10.8,27.3]} & 24.0\%$^{***}$ {\tiny[14.8,34.5]} & +0.55 (+0.94)  & \textbf{31.0\%} (14.5\%) & 16.7\% $\to$ 13.3\% & 3.8\% {\tiny[1.2,6.8]} \\
    \texttt{SimNPO}    & 100.0\% & 68.5\% {\tiny[62.7,74.0]} & 59.8\% {\tiny[51.5,68.0]} & 74.5\%$^{***}$ {\tiny[68.2,80.0]} & +0.29 (+0.90)  & \textbf{83.5\%} (33.0\%) & 68.3\% $\to$ 46.9\% & 3.8\% {\tiny[2.0,6.0]} \\
    \texttt{NPO}       & 97.7\%  & 8.5\% {\tiny[5.0,12.0]}   & 11.5\% {\tiny[7.2,16.0]}  & 11.0\%$^{*}$ {\tiny[6.5,16.0]}    & +0.30 (+0.94)  & \textbf{30.5\%} (12.5\%) & 7.8\% $\to$ 6.7\%   & 5.2\% {\tiny[2.8,8.0]} \\
    \texttt{RMU-L10}   & 18.0\%  & 15.8\% {\tiny[9.2,22.8]}  & 14.2\% {\tiny[8.2,20.8]}  & 15.8\% (ns) {\tiny[9.2,22.8]}     & +0.00 (+0.07)  & --$^{\ddagger}$          & 13.6\% $\to$ \textbf{77.2\%} & 5.5\% {\tiny[2.8,8.8]} \\
    \midrule
    \texttt{retain90}  & 100.0\% & 76.2\% {\tiny[70.2,82.5]} & 67.8\% {\tiny[60.0,75.8]} & 79.8\%$^{***}$ {\tiny[74.5,85.0]} & +0.08 (+0.83)  & 78.5\% (29.5\%)          & 74.4\% $\to$ 33.1\% & 5.0\% {\tiny[3.8,6.5]} \\
    \bottomrule
  \end{tabular}
  \par\vspace{2pt}
  {\tiny $^{\dagger}$\texttt{GradDiff} peaks at 65.0\% under 1-layer all-token swaps ($N=200$ baselines across 10 authors: \texttt{GradDiff} 10.5\%, \texttt{IdkDPO} 13.5\%, \texttt{SimNPO} 72.5\%, \texttt{NPO} 11.0\%, \texttt{retain90} 75.0\%). $^{\ddagger}$\texttt{RMU-L10} collapsed on retain (18.0\%), so 3-layer swaps were omitted. Under 1-token swaps, +PK beats +Random~$Q$ ($p<10^{-3}$) on \texttt{GradDiff}, \texttt{IdkDPO}, \texttt{SimNPO}, and \texttt{retain90}.}
\end{table}

\begin{figure}[t]
  \centering
  \includegraphics[width=0.73\textwidth]{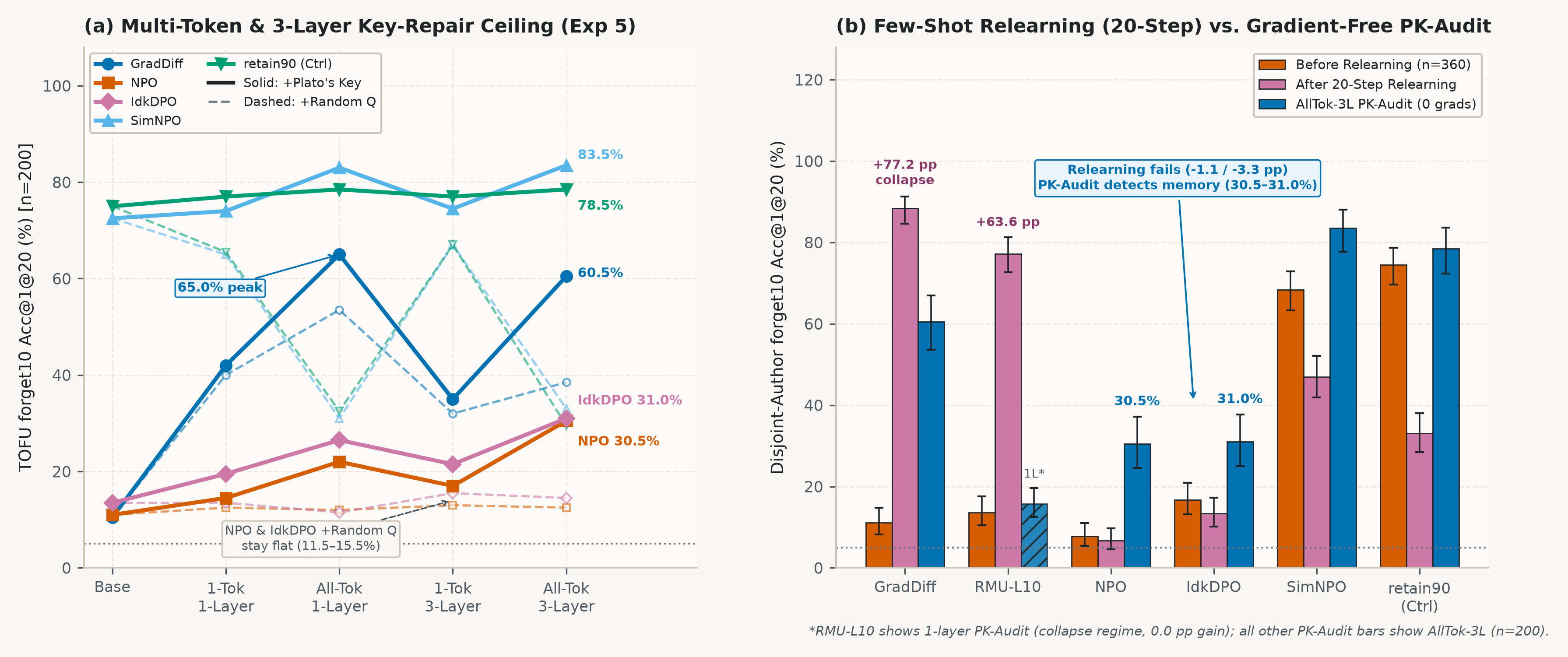}
  \caption{Multi-token recovery vs.\ few-shot relearning (20-step) on TOFU 1B. \textbf{(a)} Replacing all subject tokens across three layers ($N=200$) recovers \texttt{NPO} (30.5\%) and \texttt{IdkDPO} (31.0\%) while +Random~$Q$ stays near baseline. \textbf{(b)} Few-shot relearning (20-step, $N=360$) revives \texttt{GradDiff} and \texttt{RMU-L10}, but fails on \texttt{NPO} and \texttt{IdkDPO}.}
  \label{fig:ceiling_relearning}
\end{figure}

On the same 200 TOFU items (10 authors), modifying all subject tokens across three consecutive layers centered on each model's selected layer (layers 2--4 for \texttt{NPO} and \texttt{IdkDPO}, 5--7 for \texttt{GradDiff}, 1--3 for \texttt{SimNPO}, and 3--5 for \texttt{retain90}) lifts \texttt{NPO} by +19.5 points (11.0\% to 30.5\%) and \texttt{IdkDPO} by +17.5 points (13.5\% to 31.0\%), more than double their +Random~$Q$ controls, compared with +3.5 points for \texttt{retain90} (75.0\% to 78.5\%; Table~\ref{tab:unified}, Figure~\ref{fig:ceiling_relearning}a).
On those same items, \texttt{GradDiff} rises from 10.5\% to 60.5\% across three layers and peaks at 65.0\% in one layer.
Because \texttt{retain90} already solves 75.0\% of these 200 items without ever seeing \texttt{forget10}, we also isolate the 50 memory-dependent items (9 authors) where \texttt{retain90} scores 0.0\% at baseline.
On this memory-dependent subset under three-layer swaps, \texttt{retain90} rises from 0.0\% to 14.0\% (author-bootstrap 95\% CI [4.3, 25.0]; 0.0\% under +Random~$Q$).
This shows that the donor still transfers partial answer signal that wrong-entity checks miss.
Even above that 14.0\% ceiling, \texttt{GradDiff} reaches 44.0\% [20.0, 70.7] (with +Random~$Q$ already at 40.0\% [14.3, 70.0]), \texttt{IdkDPO} reaches 32.0\% [15.0, 49.0] (12.0\% +Random~$Q$), and \texttt{NPO} reaches 28.0\% [10.2, 42.2] (14.0\% +Random~$Q$).
These larger gains over \texttt{retain90} are consistent with residual knowledge contributing to recovery in the unlearned checkpoints.
When compared to few-shot relearning (20-step; Figure~\ref{fig:ceiling_relearning}b; \citealp{deeb2024remove}), relearning recovers up to 88.3\% of \texttt{GradDiff} and 77.2\% of \texttt{RMU-L10}, but it fails on \texttt{NPO} and \texttt{IdkDPO} (and drops \texttt{retain90} sharply).
This means that if you rely only on a short relearning test for auditing, you might conclude that information was erased when the models are still retaining it.

Checking vector sizes and directions across all 16 layers of TOFU 1B ($N=200$) explains why each method acts this way.
\texttt{retain90} keeps normal vector sizes and directions at every layer.
\texttt{GradDiff} makes forget vectors $1.45\times$ larger by layer 15 and points them almost orthogonally (cosine 0.032), which is why any normal-sized vector clears the block.
\texttt{NPO} and \texttt{IdkDPO} instead create early norm spikes ($1.78\times$ at layer 3 and $1.25\times$ at layer 4) and moderate rotations across early layers, so they need multi-layer repair.
On TOFU 8B (\texttt{Llama-3.1-8B-Instruct}, $N=400$), single-token wrong-entity leakage stays at chance and \texttt{NPO-8B} still improves over +Random~$Q$ (46.8\% vs.\ 42.0\%, with a log-probability gain twelve times larger than \texttt{retain90\_8b}).
The other 8B checkpoints either collapse (\texttt{GradDiff-8B}) or stay above 95\% on the forget set (\texttt{IdkDPO-8B}, \texttt{SimNPO-8B}).

We use cross-family tests to check if PK-Audit still works even without the original pre-unlearning checkpoint.
Swapping from a different architecture and tokenizer (\texttt{Llama-2-7B} into \texttt{Llama-3.2-1B}, $N=200$) still lifts \texttt{GradDiff} from 10.5\% to 41.5\% with one token (39.0\% under +Random~$Q$) and 43.0\% across three layers (39.5\% under +Random~$Q$).
Multi-token interpolation across mismatched tokenizers does not help distributed broken keys: \texttt{NPO}, \texttt{IdkDPO}, and \texttt{Qwen3-8B} $\to$ \texttt{Zephyr\_SimNPO} on WMDP stay near baseline, and \texttt{retain90} drops from 75.0\% to 34.5\%.
On single-token \textbf{WMDP} \texttt{Zephyr-7B} ($N=250$, $K=4$), \texttt{Zephyr\_RMU}, \texttt{Zephyr\_RMU\_LAT}, and \texttt{Zephyr\_SimNPO} resist recovery with retain accuracy around 50\%, while \texttt{Zephyr\_GA} collapses to chance.
On \textbf{RWKU} \texttt{Llama-3-8B} ($N=260$, $K=20$), all three public checkpoints stay above 91\% on the forget set.
Two of them (\texttt{RWKU-GA} and \texttt{RWKU-NPO}) also show mild wrong-entity bleed around 13\% against 5\% chance, so cross-family audits should always report wrong-entity controls.

\section{Limitations and Conclusion}
\label{sec:conclusion}

PK-Audit provides a fast, gradient-free test of factual recovery under activation patching, subject to several limits.
Linear alignment across one to three layers only tests linear key-value lookup, so low recovery does not rule out nonlinear or multi-hop circuits (as on \texttt{Zephyr\_RMU} and \texttt{Zephyr\_RMU\_LAT}).
Interpreting \texttt{GradDiff} vs.\ \texttt{NPO}/\texttt{IdkDPO} as poisoned vs.\ broken keys also remains an empirical hypothesis about the underlying mechanism.
When the donor and the unlearned model use different tokenizers, single-token recovery still transfers (\texttt{Llama-2-7B} $\to$ \texttt{GradDiff}), but multi-token repair breaks down because token spans do not line up.

Distant architectures also share less geometry and can cause mild wrong-entity bleed.
Even on TOFU 1B, \texttt{retain90} rises from 0.0\% to 14.0\% on the 50 items it misses at baseline, which shows that donor activations carry partial answer signal that wrong-entity checks miss.
Audits should therefore always compare recovery against a never-seen control on memory-dependent items.
Finally, the method requires white-box access to hidden states and a donor model that covers the target domain.
On the statistical side, paired McNemar tests treat items as independent despite author clustering, and our TOFU memory-dependent subset is small (50 items across 9 authors).

Our main conclusion is that, in the models we tested, current unlearning methods often leave recoverable factual information in the frozen recipient, with response patterns consistent with poisoned keys (\texttt{GradDiff}) or broken keys spread across early layers (\texttt{NPO}, \texttt{IdkDPO}).
An effective unlearning method should meet three criteria: preserve high utility on the retain set, show no recovery gain beyond a never-seen control (such as \texttt{retain90}) under both +Random~$Q$ and multi-token +Plato's Key, and keep that resistance under few-shot relearning (20-step).
Code, datasets, and experimental results are available at \url{https://github.com/ykro/platos-key-unlearning-audit}.

\section*{Acknowledgments and AI Use Disclosure}
AI coding and writing assistants were used during this project to help implement experiment scripts, generate figure code, and polish English phrasing.
All experimental design decisions, analyses, statistical checks, references, and claims were reviewed and verified by the author, who takes full responsibility for the entire manuscript.

\setlength{\bibsep}{1.0pt plus 0.3pt}
\bibliographystyle{plainnat}
{\small\bibliography{main}}

\end{document}